\documentclass[10pt,a4paper,oneside]{article}

\usepackage[a4paper,
  textwidth=468pt, textheight=622pt, centering,
  headheight=50pt, headsep=12pt, footskip=18pt,
  footnotesep=24pt plus 2pt minus 12pt]{geometry}
\usepackage{txfonts}

\usepackage[T1]{fontenc}
\usepackage[utf8]{inputenc}
\usepackage[numbers]{natbib}    
\usepackage{lineno,hyperref}
\modulolinenumbers[1]
\usepackage{enumerate}          

\usepackage{graphicx}%
\usepackage{multirow}%
\usepackage{amsmath,amssymb,amsfonts}%
\usepackage{amsthm}%
\usepackage{mathrsfs}%
\usepackage[title]{appendix}%
\usepackage{xcolor}%
\usepackage{textcomp}%
\usepackage{booktabs}%
\usepackage{algorithm}%
\usepackage{algorithmicx}%
\usepackage{algpseudocode}%
\usepackage{listings}%
\usepackage[all]{xy}
\usepackage{color}
\usepackage{tikz}
\usetikzlibrary{arrows.meta}
\usepackage{tikz-cd}

\makeatletter
\renewcommand\section{\@startsection{section}{1}{\z@}%
  {18\p@ \@plus 6\p@ \@minus 3\p@}{9\p@ \@plus 6\p@ \@minus 3\p@}%
  {\normalsize\bfseries\boldmath}}
\renewcommand\subsection{\@startsection{subsection}{2}{\z@}%
  {12\p@ \@plus 6\p@ \@minus 3\p@}{3\p@ \@plus 6\p@ \@minus 3\p@}%
  {\normalfont\normalsize\itshape}}
\renewcommand\@seccntformat[1]{\csname the#1\endcsname.\hspace{0.5em}}
\makeatother

\newtheorem{theorem}{Theorem}
\newtheorem{proposition}[theorem]{Proposition}
\newtheorem{example}{Example}
\newtheorem{remark}{Remark}
\newtheorem{lemma}{Lemma}
\newtheorem{corollary}{Corollary}
\newtheorem{definition}{Definition}

\newcommand{\np}[1]{ }

\begin{document}

\begin{center}
{\Large Lattice operations and negations on dual hesitant fuzzy sets and intuitionistic hesitant fuzzy sets\footnote{The authors are listed in alphabetical order. All the authors contributed equally to this work.}\par}
\vspace{12pt}
{\normalsize Luis Merino$^{a}$, Gabriel Navarro$^{a,}$\footnote{Corresponding author. Department of Algebra, University of Granada, c/ Periodista Daniel Saucedo Aranda s/n, E18071 Granada, Spain.}, Carlos Salvatierra$^{b}$, Evangelina Santos$^{a}$\par}
\vspace{6pt}
{\footnotesize\itshape
$^{a}$Department of Algebra and IMAG, University of Granada\\
$^{b}$Department of Algebra, University of Granada\par}
\end{center}
{\renewcommand\thefootnote{}\footnotetext{\emph{Email addresses:} \href{mailto:lmerino@ugr.es}{lmerino@ugr.es} (Luis Merino), \href{mailto:gnavarro@ugr.es}{gnavarro@ugr.es} (Gabriel Navarro), \href{mailto:carlosss@ugr.es}{carlosss@ugr.es} (Carlos Salvatierra), \href{mailto:esantos@ugr.es}{esantos@ugr.es} (Evangelina Santos)}}

\vspace{12pt}
\noindent\rule{\textwidth}{0.4pt}

\noindent\textbf{Abstract}

\vspace{6pt}
\noindent Dual hesitant fuzzy sets provide a natural model to represent uncertainty by allowing several possible values for both membership and non-membership degrees. However, the usual operations defined on these sets do not generate a lattice structure, which limits their algebraic treatment and may lead to undesirable behaviour in practical applications. In this paper, we address this problem by embedding dual hesitant fuzzy sets into a larger lattice, namely intuitionistic hesitant fuzzy sets. This approach allows us to define operations on dual hesitant fuzzy sets by restriction from the extended structure, ensuring that the resulting operations are well defined and compatible with their defining constraints. The construction is carried out over an arbitrary bounded lattice and is related to the lattice of intervals of the underlying structure. When restricted to the hesitant case, it provides a natural setting in which different fuzzy models can be compared and handled simultaneously within a single framework.
This also allows negations on the unit interval to be extended to intuitionistic hesitant fuzzy sets and subsequently restricted to dual hesitant fuzzy sets.

\vspace{6pt}

\vspace{-6pt}
\noindent\rule{\textwidth}{0.4pt}
\vspace{6pt}

\section{Introduction}

Since their introduction by Zadeh \cite{Zadeh1965}, fuzzy sets (FSs) have become a fundamental tool for modeling uncertainty and vagueness in a wide range of theoretical and applied contexts. Several extensions have been proposed in order to obtain more expressive forms of representing imprecision, including interval-valued fuzzy sets (IVFSs) \cite{Sambuc1971}, intuitionistic fuzzy sets (IFSs) \cite{atanassov1986intuitionistic}, hesitant fuzzy sets (HFSs) \cite{Torra2009}, or type-2 fuzzy sets (T2FSs) \cite{Zadeh1975}. Each of these models refines the representation of uncertainty by relaxing some aspects of the classical framework, as the precision of membership degrees or the relation between membership and non-membership. 

Among these extensions, HFSs allow the assignment of several membership degrees to a single element, modeling situations in which an expert hesitates among different possibilities. IFSs, on the other hand, represent uncertainty through a pair of membership and non-membership degrees constrained by an intuitionistic condition; typically, the sum of both degrees is less than or equal to one. Dual hesitant fuzzy sets (DHFSs) were introduced in \cite{DHFS} as a further generalization combining both ideas, by allowing multiple possible values for both membership and non-membership degrees. Although the model is well-motivated, the algebraic structure of DHFSs presents some difficulties. The operations originally proposed in \cite{DHFS} for these sets are based on point-wise extensions of Torra’s union and intersection \cite{Torra2009} for hesitant fuzzy elements (HFEs). Although these operations are intuitively natural, they do not yield a lattice structure on the class of dual hesitant fuzzy elements (DHFEs), see Example \ref{example3}. As a consequence, the algebraic properties required to support categorical
constructions, order-theoretic results or fixed point methods do not arise naturally. This limitation motivates the need for an alternative structural approach.

The aim of this paper is to overcome this drawback by providing a lattice structure on DHFSs. Our approach is based on a construction described in \cite{Deschrijver03} considered under weaker assumptions. To any bounded lattice $L$ equipped with a suitable negation $N$, we associate the lattice of intuitionistic elements $L_N^\#$ as pairs of membership and non-membership components subject to a compatibility condition. This construction extends classical results for the unit interval, and allows us to see intuitionistic fuzzy structures as $L_N^\#$-fuzzy sets.  In particular, we show that $L_N^\#$ is closely related to the lattice of closed intervals on $L$. We then apply this construction to the symmetric lattice-order on HFEs \cite{JMNS22}. This yields the lattice of intuitionistic hesitant fuzzy sets (IHFSs), which simultaneously generalizes HFSs and IFSs. Within this framework, we prove that the class of DHFEs embeds naturally into the class of intuitionistic hesitant fuzzy elements (IHFEs). Therefore it inherits well-defined meet and join operations. These induced operations differ in general from the classical dual hesitant operations, but they endow the class with a lattice structure fully compatible with the defining constraint of DHFEs. 

In addition, we develop a theory of negations within the proposed lattice-theoretic framework. Negations play a central role in fuzzy logic and decision processes \cite{Trillas}, and their definition must respect the underlying order structure. We study negations on HFEs under the symmetric order, providing a characterization of those induced by point-wise negations on the unit interval. These results are then extended to intuitionistic fuzzy structures over bounded lattices via the construction of $L_N^\#$, and, in particular, to the lattice of IHFEs. Since DHFSs are embedded into IHFEs, this allows us to define induced negations on DHFSs.

The remainder of the paper is organized as follows. Section~ \ref{sec:preliminaries}  recalls the necessary background on lattice theory and fuzzy set models, including hesitant and intuitionistic fuzzy sets, as well as the symmetric order on hesitant fuzzy elements. In Section~\ref{sec:DHFS}, we introduce the lattice of intuitionistic elements over bounded lattices and we particularize it to the hesitant setting, obtaining the lattice of intuitionistic hesitant fuzzy elements. We also show that dual hesitant fuzzy elements embed into this structure and analyze the induced lattice operations. Section~\ref{sec:negations} is devoted to the study of negations: we first investigate negations on hesitant fuzzy elements under the symmetric order, then extend these results to intuitionistic lattice-valued structures, and finally particularize them to intuitionistic hesitant and dual hesitant fuzzy sets. Finally, Section~\ref{sec:conclusion} concludes the paper and outlines possible directions for future research.

\section{Preliminaries}\label{sec:preliminaries}

In this section we recall some elementary concepts from lattice theory and fuzzy set theory, see for instance \cite{Gratzer11} for a basic reference. 

A partially ordered set (or poset) is a pair \( (P, \leq) \) where \( P \) is a set and \( \leq \) is a binary relation satisfying reflexivity, antisymmetry, and transitivity. A poset is said to be bounded if it has a least element \( 0 \) and a greatest element \( 1 \), such that \( 0 \leq p \leq 1 \) for all \( p \in P \). Given a poset \( (P, \leq) \), the least upper bound (or supremum) of \( a, b \in P \), if exists, is an element \( c \in P \) such that \( a, b \leq c \), and if \( c' \) is any other element satisfying \( a, b \leq c' \), then \( c \leq c' \). The greatest lower bound (or infimum) is defined dually.

A poset \( L \) is called a lattice if every pair \( a,b \in L \) has both a supremum \( a \lor b \) and an infimum \( a \land b \). Equivalently, a lattice can be defined as a set \( L \) equipped with two binary operations \( \land \) and \( \lor \) satisfying associativity, commutativity, idempotency, and the absorption laws. The connection between both formulations is given by
\[
a \leq b \iff a \lor b = b \iff a \land b = a.
\]
Thus, every lattice induces a poset, but not every poset is a lattice. A bounded lattice is a lattice with least and greatest elements \( 0,1 \in L \) such that
\[
a \land 0 = 0, \quad a \lor 1 = 1, \quad a \land 1 = a, \quad a \lor 0 = a, \quad \forall a \in L.
\]

Given a poset \( L \), an \emph{\(L\)-valued fuzzy set} (or simply an \emph{\(L\)-fuzzy set}) on a universe \( X \) \cite{Goguen67} is a mapping
\[
A: X \to L.
\]
 If \( L \) is a bounded lattice with operations \( \land_L, \lor_L \) and order \( \leq_L \), then the class of all $L$-fuzzy sets becomes a bounded lattice under the pointwise operations
\[
(f \sqcap g)(x) = f(x) \land_L g(x), \qquad
(f \sqcup g)(x) = f(x) \lor_L g(x),
\]
and order
\[
f \sqsubseteq g \iff f(x) \leq_L g(x), \quad \forall x \in X.
\]
As a particular case, if \( L = [0,1] \) with the usual min--max lattice structure, we recover the classical fuzzy sets operations introduced by Zadeh \cite{Zadeh1965}.

The study of fuzzy negations originates in the work of Trillas~\cite{Trillas},
who introduced the general notion of a fuzzy negation as a decreasing mapping
\(N\colon [0,1]\to[0,1]\) satisfying \(N(0)=1\) and \(N(1)=0\).
Formally, this can be extended verbatim to any bounded lattice $L$, and consider that a negation on  \( L \) is a mapping \( N: L \to L \) such that \( N(0) = 1 \), \( N(1) = 0 \) (boundary conditions), and, if \( a \leq b \), then \( N(b) \leq N(a) \) (antitonicity). If, in addition, \( N(N(a)) = a \) for all \( a \in L \), the negation is called involutive. One of the most important examples is the standard negation
\(n_S(x)=1-x\) on $[0,1]$, which is involutive. For bijective negations the following result holds:
\begin{proposition}\label{neg-ret}
Let \( N \) be a bijective negation on a bounded lattice \( L \). Then the following are equivalent: 
\begin{enumerate}[$i)$]
\item $N$ satisfies De Morgan's laws. That is, \( N(x \lor y) = N(x) \land N(y) \), and
 \( N(x \land y) = N(x) \lor N(y) \) for any $x,y \in L$.
 \item The inverse of $N$ is also a negation.
\end{enumerate}
 In such a case, the inverse of $N$ also satisfies De Morgan's laws.
\end{proposition}

\begin{proof}  The result is known, since $N$ is a lattice anti-isomorphism if and only if $N$ and $N^{-1}$ are order anti-isomorphism. 
\end{proof}

\begin{remark}
Regarding the conditions in Proposition \ref{neg-ret}, the involutivity of $N$ is a sufficient condition to satisfy De Morgan's laws. However, this is not necessary.  
For instance, consider the fuzzy negation on $[0,1]$ given by $1-x^2$ for any $x\in [0,1]$. It satisfies De Morgan's laws, it is bijective, but not involutive.
\end{remark}

An intuitionistic fuzzy element (IFE) \cite{atanassov1986intuitionistic} is a pair \( (a,b) \in [0,1]^2 \) such that \( a+b \le 1 \). The set of all IFEs is denoted by
\[
\mathrm{IF}([0,1]) = \{(a,b) \in [0,1]^2  \text{ such that } a+b \le 1\}.
\]
This set forms a bounded lattice with order
\[
(a,b) \le_{IF} (c,d) \iff a \le c \text{ and } d \le b,
\]
and operations
\[
(a,b) \land_{IF} (c,d) = (\min(a,c), \max(b,d)) \text{ and }
(a,b) \lor_{IF} (c,d) = (\max(a,c), \min(b,d)).
\]
An intuitionistic fuzzy set (IFS) is then a mapping \( \mathcal{A}: X \to \mathrm{IF}([0,1]) \), where, for an element $x\in X$, the values of the IFE, $\mathcal{A}(x)=(a_x,b_x)$,  represent the degrees of membership and non-membership of $x$, respectively. Hence, IFSs are precisely the \( \mathrm{IF}([0,1]) \)-fuzzy sets. 

On the other hand, an interval-valued fuzzy element (IVFE) \cite{Sambuc1971} is a closed interval \( [a,b] \subseteq [0,1] \). Denote the set of all such intervals by \( \mathrm{I}([0,1]) \). Hence, this class forms a bounded lattice under the order 
\[
[a,b] \le_{I} [c,d] \iff a \le c \text{ and } b \le d,
\]
and operations
\[
[a,b] \land_{I} [c,d] = [\min(a,c), \min(b,d)], \text{ and }
[a,b] \lor_{I} [c,d] = [\max(a,c), \max(b,d)].
\]
An interval-valued fuzzy set (IVFS) is then a mapping \( \mathcal{A}: X \to \mathrm{I}([0,1]) \). It is well known that IVFSs and IFSs are mathematically equivalent \cite{Ata99, Bustince15, CousoBustince, Deschrijver07}. Indeed, the mapping
\[
\Phi: \mathrm{I}([0,1]) \to \mathrm{IF}([0,1]), 
\]
given by \(\Phi([a,b])= (a, 1-b)\) for any closed interval \([a,b] \in \mathrm{I}([0,1])\),
is a lattice isomorphism between \( \mathrm{I}([0,1]) \) and \( \mathrm{IF}([0,1]) \).

Hesitant fuzzy sets (HFSs) \cite{Torra2009,Torra2010} generalize fuzzy sets by allowing multiple possible membership degrees for each element \( x \in X \). Each membership value is called a hesitant fuzzy element (HFE). Formally, an HFE is a nonempty subset of \( [0,1] \).  We shall denote by \( P^*([0,1]) \) the class of all nonempty subsets of \( [0,1] \). Hence, an HFS is a mapping \( \mathcal{A}: X \to P^*([0,1]) \). Torra’s original operations in HFSs \cite{Torra2009,Torra2010} are defined point-wise from
\[
A \cup_H B = \{ t \in A \cup B \mid t \ge A^- \vee B^- \}, \text{ and }
A \cap_H B = \{ t \in A \cup B \mid t \le A^+ \wedge B^+ \},
\]
where \( A^- \) and \( A^+ \) denote the infimum and supremum of \( A \), respectively. However, the class of all HFSs equipped with these operations do not form a lattice and, actually, HFSs endowed with these operations cannot be viewed as \(L\)-fuzzy sets for any lattice \(L\). This issue was studied in \cite{JMNS22}, where a lattice structure was introduced on \( P^*([0,1]) \) via the \emph{symmetric order} \( \leq^0 \), defined as follows: for any nonempty subsets \( X,Y \subseteq [0,1] \),
\[
X \leq^0 Y \iff X < (Y \setminus X) \text{ and } (X \setminus Y) < Y,
\]
where \( X < Y \) means that \( x < y \) for all \( x \in X \text{ and } y \in Y \). Note that, with this notation, trivially, for any $X\subseteq [0,1]$, $\emptyset < X$ and $X < \emptyset$. This symmetric order turns \( (P^*([0,1]), \leq^0) \) into a lattice, enabling the definition of hesitant fuzzy sets as \( L \)-fuzzy sets over this ordered structure. A \(\leq^0\)-negation is then a mapping \( N: P^*([0,1]) \to P^*([0,1]) \) satisfying:
\begin{enumerate}[i)]
\item \( N(\{0\}) = \{1\} \), \( N(\{1\}) = \{0\} \), and
\item if \( A \leq^0 B \), then \( N(B) \leq^0 N(A) \).
\end{enumerate}

Finally, we recall  that the restrictions of HFSs to FSs and IVFSs equal the classical Zadeh's operations \cite{JMNS22}, providing a solution to the problem stated in \cite[Remark 2]{Bustince15}.

\section{Dual hesitant fuzzy sets and intuitionistic hesitant fuzzy sets}\label{sec:DHFS}

Dual hesitant fuzzy sets (DHFSs), introduced by Zhu et al.~\cite{DHFS}, extend Atanassov’s intuitionistic fuzzy sets (IFSs) by allowing multiple possible values for both membership and non-membership degrees. Since their introduction, most contributions have followed two main directions. On the one hand, some works have dealt with their basic formal properties. For instance, \cite{Zhu14} develops the notion of typical DHFSs from the framework of typical hesitant fuzzy elements introduced in \cite[Def.~3.1]{Bedregal-neg}, and studies in that setting adapted versions of standard orders for hesitant information, including the optimistic and pessimistic ones from \cite{xuxia11}, together with several related operations and properties. On the other hand, other works, such as \cite{WangZhaoWei2014}, have focused mainly on aggregation procedures and decision-making issues.
 In the original definition, a dual hesitant fuzzy element (DHFE) is a pair \((A,B)\in P([0,1])\times P([0,1])\) such that the inequality \(A^{+}+B^{+}\le 1\) holds, where \(A^{+}=\sup A\) and \(B^{+}=\sup B\). Following the scheme developed in~\cite{JMNS22}, we consider here HFEs as elements of \(P^*([0,1])\). Consequently, DHFEs are regarded as elements of \(P^*([0,1])\times P^*([0,1])\), and we define the class of all DHFEs as
\[
\mathrm{D}([0,1])=\{(A,B)\in P^*([0,1])\times P^*([0,1])\text{ such that } A^{+}+B^{+}\le 1\}.
\]
A DHFS on a universe \(X\) is thus a mapping \(\mathcal{A}\colon X\to \mathrm{D}([0,1])\). 

The operations introduced for DHFSs are induced by Torra’s operations $\cup_H$ and $\cap_H$ on hesitant fuzzy sets~\cite{Torra2009,Torra2010}. Concretely, for any \((A,B),(C,D)\in D([0,1])\), these operations are defined by
\[
(A,B)\cup_D(C,D)=(A\cup_H C,\; B\cap_H D), 
\qquad 
(A,B)\cap_D(C,D)=(A\cap_H C,\; B\cup_H D).
\]
However, just as Torra's operations fail to produce a lattice structure on \(P^*([0,1])\), their dual extension does not yield a lattice structure on the class \(\mathrm{D}([0,1])\). This difficulty reveals a broader issue: although DHFSs aim to extend Atanassov’s IFSs to a more general framework, the algebraic properties required to support categorical constructions or order-theoretic results do not naturally arise from these operations. Thus, a different structural approach is required. 
To address this, here we propose to introduce the so-called intuitionistic hesitant fuzzy sets, an extension of DHFSs where the components are subject to a negation-based constraint. By first establishing a lattice structure on this broader set, we are able to derive lattice operations on DHFSs. 

\subsection{Intuitionistic fuzzy structures on bounded lattices}\label{sec31}

A procedure to construct intuitionistic fuzzy structures from arbitrary complete lattices appears in~\cite{Deschrijver03}. More precisely, if \((L,\le_L)\) is a complete lattice and \(N\colon L\to L\) is an involutive negation, the set
\[
L^\#_N=\{(x,y)\in L\times L\mid x\le_L N(y)\},
\]
endowed with the order, 

\[(x_1,y_1)\le_\#(x_2,y_2) \text{ if and only if } x_1\le_L x_2\ \text{and}\ y_1\ge_L y_2, \text{ for any } (x_1,y_1),(x_2,y_2)\in L^\#_N,\]
forms a complete lattice whose infimum and supremum are given by 
\[
(x_1,y_1)\wedge_\#(x_2,y_2)=(x_1\wedge_L x_2,\; y_1\vee_L y_2),
\]
\[
(x_1,y_1)\vee_\#(x_2,y_2)=(x_1\vee_L x_2,\; y_1\wedge_L y_2).
\]
for any $(x_1,y_1),(x_2,y_2)\in L^\#_N$.
Although the result is stated for complete lattices, the same construction works under the weaker assumption that \(L\) is bounded. In this case, the pair \((L^\#_N,\le_\#)\) becomes a bounded lattice containing canonical copies of the original structure.  The reason Deschrijver and Kerre \cite{Deschrijver03} assume completeness is to satisfy the requirements of a classical result by Birkhoff \cite{Birkhoff}, which ensures that the resulting set of IFEs (or IVFEs) is itself a complete lattice. Actually, the negation $N$ does not need to be involutive.

\begin{proposition}
Let $(L, \le_L, \wedge_L, \vee_L, 0, 1)$ be a bounded lattice and $N: L \to L$ be a negation. If $N$ satisfies the De Morgan laws, then $(L_N^{\#}, \le_{\#})$ is a bounded lattice with operations
    $$(x_1, y_1) \wedge_{\#} (x_2, y_2) = (x_1 \wedge_L x_2, y_1 \vee_L y_2), \text{ and } (x_1, y_1) \vee_{\#} (x_2, y_2) = (x_1 \vee_L x_2, y_1 \wedge_L y_2),$$
for any $(x_1,y_1),(x_2,y_2)\in L_N^\#$. Furthermore, the minimum and maximum elements are $0_{\#} = (0, 1)$ and $1_{\#} = (1, 0)$, respectively.
\end{proposition}

\begin{proof}
To prove that $(L_N^{\#}, \le_{\#})$ is a bounded lattice, we must show that for any $(x_1, y_1), (x_2, y_2) \in L_N^{\#}$, the operations are well-defined and verify the bounded lattice axioms. Indeed, let $(x_1, y_1), (x_2, y_2) \in L_N^{\#}$, so $x_1 \le_L N(y_1)$ and $x_2 \le_L N(y_2)$. 
Then, $x_1 \wedge_L x_2 \le_L N(y_1) \wedge_L N(y_2)$. 
Applying De Morgan's law, $N(y_1) \wedge_L N(y_2) = N(y_1 \vee_L y_2)$. 
Thus, $x_1 \wedge_L x_2 \le_L N(y_1 \vee_L y_2)$, and the infimum is well-defined.
For supremum, we may proceed analogously.  Now, since the order $\le_{\#}$ is defined component-wise (using the order $\le_L$ and its opposite on $L$), and the operations $\wedge_{\#}$ and $\vee_{\#}$ are also component-wise, they automatically satisfy the properties of commutativity, associativity, and absorption inherited from the lattice $L$.  Moreover, $(x_1 \wedge_L x_2, y_1 \vee_L y_2)$ is clearly the greatest lower bound because $x_1 \wedge_L x_2$ is the greatest lower bound of the first components in $L$, and $y_1 \vee_L y_2$ is the least upper bound of the second components in $L$, which corresponds to the greatest lower bound in the opposite order $\ge_L$. It is straightforward to check that the elements $0_{\#} = (0, 1)$ and $1_{\#} = (1, 0)$ are the minimum and maximum, respectively, of the lattice, so it is a bounded lattice. 
\end{proof}

\begin{definition}
Let \((L,\le_L)\) be a bounded lattice and \(N\colon L\to L\) a negation satisfying De Morgan's laws. An \(L\)-intuitionistic fuzzy set (relative to \(N\)) on a universe \(X\) is a mapping \(A\colon X\to L^\#_N\). That is, the intuitionistic \(L\)-fuzzy sets are precisely the \(L^\#_N\)-fuzzy sets.
\end{definition}

This construction naturally recovers classical intuitionistic fuzzy sets: letting \(L=[0,1]\) and \(N(x)=1-x\), one obtains that \(L^\#_N=\mathrm{IF}([0,1])\), the standard intuitionistic lattice \(\{(x,y)\mid x+y\le 1\}\). In this context, ordinary fuzzy sets embed into intuitionistic fuzzy sets through the lattice morphism \(\phi\colon [0,1]\to \mathrm{IF}([0,1])\) given by \(\phi(x)=(x,1-x)\) for any \(x\in [0,1]\). We may also state this relation in general. Here, by $L^{op}$ we mean the lattice $L$  endowed with the opposite order.

\begin{proposition}\label{prop:emb}
Let \((L,\le_L)\) be a bounded lattice and \(N\colon L\to L\) a negation satisfying De Morgan's laws.  The mapping
\[
\phi\colon L^{op}\to L^\#_N,\] given by \(\phi(x)=(N(x),x)
\) for any \(x\in L\) is a injective lattice morphism. Moreover, if, additionally, $N$ is bijective, the mapping
\[
\psi\colon L\to L^\#_N,\] given by \(\psi(x)=(x,N^{-1}(x))
\) for any \(x\in L\),
provides a lattice morphism which induces an embedding from the class of \(L\)-fuzzy sets into the class of intuitionistic \(L\)-fuzzy sets.
\end{proposition}

\begin{proof} Clearly, $\phi$ is well-defined and injective. Now, since $N$ verifies the De Morgan's laws, we compute
\[
\phi(x\wedge_{L^{op}} y)=\phi(x\vee_{L} y)=(N(x\vee_L y),\, x\vee_L y)=(N(x)\wedge_L N(y),\, x\vee_L y)
=\phi(x)\wedge_\#\phi(y),
\]
and similarly
\[
\phi(x\vee_{L^{op}} y)=\phi(x)\vee_\#\phi(y).
\]
For the second statement, by Proposition \ref{neg-ret}, $N^{-1}$ is also a negation and verifies De Morgan's laws. The proof is then analogous to the one for $\phi$.
\end{proof}

\noindent
In addition to the embeddings defined above, there are other natural ways to embed $L$ into $L^\#_N$. For example, the mappings
\[
\psi_0 : L \to L^\#_N, \qquad \psi_0(x) = (x,0),
\]
and
\[
\phi_0 : L^{op} \to L^\#_N, \qquad \phi_0(x) = (0,x),
\]
for any $x\in L$,
are both well defined, and order-preserving embeddings.

\begin{corollary}
Let $(L,\leq_L)$ be a bounded lattice and let $N \colon L \to L$ be an involutive negation. The mapping
\[
\psi \colon L \to L^\#_N, \qquad \psi(x) = (x, N(x)),
\]
is an injective lattice morphism that defines an embedding of the class of $L$-fuzzy sets into the class of intuitionistic $L$-fuzzy sets.
\end{corollary}

An important structural property of $L_N^{\#}$ is its relationship with the lattice of closed intervals of the underlying lattice $L$. For any $a,b\in L$ with $a\leq_L b$, we shall denote by $[a,b]$ the closed interval from $a$ to $b$ as the set $[a,b]=\left \{ x \in L \text{ such that } a\leq_L x \text{ and } x\leq_L b \right \}.$ Let then $I(L)$ be the class of all closed intervals in $L$,
$$I(L) =\left \{ [a, b] \text{ such that } a, b \in L \text{ and } a \le_L b \right \}$$ equipped with the standard interval order $\leq_I$, i.e., for any $[a_1, b_1], [a_2, b_2]\in I(L)$, 
$[a_1, b_1] \le_I [a_2, b_2]$ if and only if  $a_1 \le_L a_2 \text{ and } b_1 \le_L b_2$.

\begin{theorem}\label{th:interval}
Let $(L, \le_L)$ be a bounded lattice, $N$ a negation on $L$ satisfying De Morgan's laws and $\Psi: L_N^{\#} \to I(L)$ the mapping defined by
 $\Psi(x, y) = [x, N(y)]$ for any $(x,y)\in L_N^\#$. Then $\Psi$ is a lattice mapping from $(L_N^{\#}, \le_{\#})$ to $(I(L), \le_I)$. Moreover, if $N$ is injective (resp. surjective), then $\Psi$ is injective  (resp. surjective).
\end{theorem}

\begin{proof}
First, we prove that $\Psi$ is well-defined. For any $(x, y) \in L_N^{\#}$, we have $x \le N(y)$ by definition, which ensures that $[x, N(y)]$ is a valid interval in $I(L)$. Regarding the order preservation, let $(x_1, y_1), (x_2, y_2) \in L_N^{\#}$. Then,
\begin{align*}
(x_1, y_1) \le_{\#} (x_2, y_2) \iff & x_1 \le_L x_2 \text{ and } y_1 \ge_L y_2 \\
\Longrightarrow & x_1 \le_L x_2 \text{ and } N(y_1) \le_L N(y_2) \\
\iff & [x_1, N(y_1)] \le_I [x_2, N(y_2)] \\
 \iff & \Psi(x_1,y_1) \le_I \Psi(x_2,y_2).
\end{align*}
With respect to the lattice operations, let $(x_1, y_1), (x_2, y_2) \in L_N^{\#}$. Then,
\begin{align*}
\Psi((x_1, y_1) \wedge_{\#} (x_2, y_2)) &= \Psi( x_1 \wedge_L x_2,y_1 \vee_L y_2) \\
&= [x_1 \wedge_L x_2,N(y_1 \vee_L y_2)]  \\
&= [x_1 \wedge_L x_2,N(y_1) \wedge_L N(y_2)]  \\
&= [x_1,N(y_1)] \wedge_I  [x_2,N(y_2)] \\
&= \Psi(x_1,y_1)\wedge_I \Psi(x_2,y_2).
\end{align*}
The compatibility with the supremum may be proved similarly. Therefore, $\Psi$ is a lattice mapping. Let now suppose that $N$ is injective, and let $(x,y),(x',y')\in L_N^\#$ such that
$$[x,N(y)] = \Psi(x,y) = \Psi(x',y')= [x',N(y')].$$
Then $x=x'$ and $N(y)=N(y')$, so $y=y'$ by the injectivity of $N$. Therefore, $(x,y)=(x',y')$ and $\Psi$ is injective. If $N$ is surjective, given $[x,y]\in I(L)$, there exists some $z\in L$ such that $N(z)=y$, hence, $\Psi(x,z)=[x,N(z)]=[x,y]$. Thus $\Psi$ is also surjective.
\end{proof}

A natural question arises regarding how the choice of the negation $N$ determines the structure of $L_N^{\#}$. While, in general, it is not possible to establish a relation between both lattices,  as a consequence of Theorem \ref{th:interval}, the underlying lattice structure is independent whenever the chosen negations are bijective.

\begin{corollary}
Let $N_1, N_2: L \to L$ be two bijective negations on a bounded lattice $L$ satisfying De Morgan's laws. Then, the lattices $(L_{N_1}^{\#}, \le_{\#})$ and $(L_{N_2}^{\#}, \le_{\#})$ are isomorphic.
\end{corollary}

\begin{proof}
It follows from Theorem \ref{th:interval}, since both lattices are isomorphic to $I(L)$.
\end{proof}

\subsection{Intuitionistic hesitant fuzzy sets}

The symmetric order \(\leq^0\) introduced in~\cite{JMNS22} endows \(P^*([0,1])\) with a bounded lattice structure in which the least and greatest elements are, respectively, \(\{0\}\) and \(\{1\}\). For this order, the map
\[
N\colon P^*([0,1])\to P^*([0,1]),\]
given by \(N(A)=1-A=\{1-a\mid a\in A\}\) for any \(A\in P^*([0,1])\),
acts as an involutive negation. Indeed, it satisfies \(N(\{0\})=\{1\}\), \(N(\{1\})=\{0\}\), and Proposition~26 in~\cite{JMNS22} establishes that
\(A\le^0B\) if and only if \(1-B\le^0 1-A\).
Consequently, the construction of \(L^\#_N\) applied to \((P^*([0,1]),\le^0)\) yields the lattice
\[
\mathrm{IH}([0,1])=\{(A,B)\in P^*([0,1])\times P^*([0,1])\mid A\le^0 1-B\},
\]
whose elements we may call intuitionistic hesitant fuzzy elements (IHFEs), with order defined as
\[
(A,B)\le^*(C,D)\text{ if and only if } A\le^0 C\ \text{and}\ D\le^0 B,
\]
for any $(A,B),(C,D)\in IH([0,1])$, and lattice operations
\[
(A,B)\wedge^*(C,D)=(A\wedge^0 C,\;B\vee^0 D), \text{ and }
(A,B)\vee^*(C,D)=(A\vee^0 C,\;B\wedge^0 D).
\]

\begin{example}
Let us illustrate these operations by the following example. Let
\[
H_1=(A,B)= (\{0.1,0.2\},\{0.6,0.7\}) \text{ and }
H_2=(C,D)= (\{0.2,0.3\},\{0.5,0.7,0.8\}).
\]
Observe that $A\leq^0 1-B =\{0.3,0.4\}$ and $C\leq^0 1-D=\{0.2,0.3,0.5\}$, so $H_1$ and $H_2$ are IHFEs.
Then,
$$\begin{array}{rl} 
H_1\wedge^* H_2 = & \left (\{0.1,0.2\}\wedge^0 \{0.2,0.3\}, \{0.6,0.7\}\vee^0 \{0.5,0.7,0.8\} \right )\\
=& \left (\{0.1,0.2\},\{0.7,0.8\} \right ),
\end{array}$$
 and 
 $$\begin{array}{rl} 
H_1\vee^* H_2 = & \left (\{0.1,0.2\}\vee^0 \{0.2,0.3\}, \{0.6,0.7\}\wedge^0 \{0.5,0.7,0.8\} \right )\\
=& \left (\{0.2,0.3\},\{0.5\}\right ).
\end{array}$$
\end{example}

\begin{definition}
An Intuitionistic Hesitant Fuzzy Set (IHFS) over a universe set $X$ is a mapping \(X\to \mathrm{IH}([0,1]) \), i.e., it is an \(\mathrm{IH}([0,1])\)-fuzzy set.
\end{definition}
Observe that IHFSs simultaneously generalize HFSs and IFSs: the first component behaves like a hesitant membership degree and the second like a hesitant non-membership degree, subject to a negation-based constraint. Moreover, several embeddings between FSs, HFSs, IFSs and IHFSs arise from lattice morphisms. In particular, for a fixed universe $X$, we have the following commutative diagram:
$$\begin{tikzcd}[row sep=4em, column sep=5em]
\mathrm{FS}(X) \arrow[r, hook] \arrow[d, hook] 
  & \mathrm{IFS}(X) \arrow[d, hook] \\
\mathrm{HFS
}(X) \arrow[r, hook] 
  & \mathrm{IHFS}(X)
\end{tikzcd}$$
where these embeddings are induced point-wise from the following lattice maps:
$$\begin{tikzcd}[row sep=4em, column sep=5.5em]
([0,1],\le) 
    \arrow[r, "\phi"] 
    \arrow[d, "\psi"'] 
  & (\mathrm{IF}([0,1]),\le_{IF}) 
        \arrow[d, "\overline{\psi}"] \\
(P^*([0,1]),\le^0) 
    \arrow[r, "\overline{\phi}"'] 
  & (\mathrm{IH}([0,1]),\le^*)
\end{tikzcd}$$
where $\phi(x)=(x,1-x)$ and $\psi(x)=\{ x\}$ for any $x\in [0,1]$,  
$\overline{\psi}(a,b)=(\{ a\}, \{ b\} )$ for any $(a,b)\in \mathrm{IF}([0,1])$, and  $\overline{\phi}(A)=(A,1-A)$ for any $A\in P^*([0,1])$. Observe that $\phi$ and $\overline{\phi}$ are the embeddings considered in Proposition \ref{prop:emb}, while $\psi$ is the usual embedding from $[0,1]$ to $\mathcal{P}^*([0,1])$ as singletons.

These maps express that a classical fuzzy degree is simultaneously a precise membership degree, a degenerate hesitant set, and an intuitionistic pair. Similarly, a hesitant element becomes an intuitionistic hesitant element by attaching to \(A\) its negation \(1-A\), which serves as a hesitant non-membership degree.

Alternative embeddings arise from the correspondence between IFSs and interval-valued fuzzy sets (IVFSs), and the different embeddings from $[0,1]$ onto $I([0,1])$, as discussed in~\cite{Lobillo18}. These yield additional injective lattice morphisms:
\[
\begin{tikzcd}[row sep=3em, column sep=4em]
{x} \arrow[r, mapsto] \arrow[d, mapsto] & {(0,1-x)} \arrow[d, mapsto] \\
{[0,x]} \arrow[r, mapsto] & {([0,x],[1-x,1])}
\end{tikzcd}
\]
and
\[
\begin{tikzcd}[row sep=3em, column sep=4em]
{x} \arrow[r, mapsto] \arrow[d, mapsto] & {(x,0)} \arrow[d, mapsto] \\
{[x,1]} \arrow[r, mapsto] & {([x,1],[0,1-x])}
\end{tikzcd}
\]
for any $x\in [0,1]$.

\subsection{Lattice operations on dual hesitant fuzzy sets}

Having established the general framework, we now return to DHFEs. The key step to derive valid operations on \(\mathrm{D}([0,1])\) is to observe that DHFEs embed into \(\mathrm{IH}([0,1])\). This ensures that the lattice structure of \(\mathrm{IH}([0,1])\) can be transferred to \(\mathrm{D}([0,1])\) whenever \(\mathrm{D}([0,1])\) is closed under \(\wedge^*\) and \(\vee^*\).

\begin{lemma}
We have \(\mathrm{D}([0,1])\subseteq\mathrm{IH}([0,1])\).
\end{lemma}

\begin{proof}
Let \((A,B)\in \mathrm{D}([0,1])\). Then \(A^{+}+B^{+}\le 1\). Hence \(A^{+}\le 1-B^{+}=(1-B)^{-}\). By \cite[Proposition 30]{JMNS22},
$$A \leq^0 \{A^+\} \leq^0 \{(1-B)^-\} \leq^0 (1-B).$$

\end{proof}

To guarantee that the lattice operations of \(\mathrm{IH}([0,1])\) restrict to \(\mathrm{D}([0,1])\), we need the following lemma about the suprema under the symmetric lattice operations.

\begin{lemma}
For all \(A,B\in P^*([0,1])\), the following inequalities hold
\begin{enumerate}[$i)$]
\item \((A\land^0 B)^+\le \min\{A^{+},B^{+}\}\),
\item \((A\lor^0 B)^+\le \max\{A^{+},B^{+}\}\).
\end{enumerate}
\end{lemma}

\begin{proof}
Since \(A\land^0 B\le^0 A\) and \(A\land^0 B\le^0 B\), by \cite[Lemma 27]{JMNS22}, one has \((A\land^0 B)^+\le A^{+}\) and \((A\land^0 B)^+\le B^{+}\), giving the first inequality. For the second one, Theorem~42 in~\cite{JMNS22} implies that \(A\lor^0 B\subseteq A\cup B\), so
\[
(A\lor^0 B)^+\le (A\cup B)^+=\max\{A^+,B^+\}.
\]
\end{proof}

\begin{theorem}\label{operationsDHFS}
 \((\mathrm{D}([0,1]),\le^*)\) is a sublattice of \((\mathrm{IH}([0,1]),\le^*)\). In particular, for all \((A,B),(C,D)\in \mathrm{D}([0,1])\), both
\[
(A,B)\wedge^*(C,D)=(A\wedge^0 C,\;B\vee^0 D)
\]
and
\[
(A,B)\vee^*(C,D)=(A\vee^0 C,\;B\wedge^0 D)
\]
belong to \(\mathrm{D}([0,1])\).
\end{theorem}

\begin{proof}
Let \((A,B),(C,D)\in \mathrm{D}([0,1])\). We prove the closure of \(\mathrm{D}([0,1])\) under \(\wedge^*\). Using the previous lemma,
\[
(A\wedge^0 C)^+\le \min\{A^{+},C^{+}\}
\text{ and }
(B\vee^0 D)^+\le \max\{B^{+},D^{+}\}.
\]
If \(\min\{A^{+},C^{+}\}=A^{+}\), then, since \((C,D)\in \mathrm{D}([0,1])\), we have \(D^{+}\le 1-C^{+}\le 1-A^{+}\). Since, by hypothesis, $B^+\leq 1-A^+$, then
\[
\max\{B^{+},D^{+}\}\le 1-A^{+},
\]
and therefore
\[
(A\wedge^0 C)^+ + (B\vee^0 D)^+\le A^{+}+ (1-A^{+})=1.
\]
The case \(\min\{A^{+},C^{+}\}=C^{+}\) is symmetric. The proof for \(\vee^*\) follows analogously by exchanging minima and maxima.
\end{proof}

The lattice operations of \(\mathrm{D}([0,1])\) induced by this theorem differ in general from the classical operations on DHFSs. They reflect the intuitionistic nature of the embedding into \(\mathrm{IH}([0,1])\) and yield a richer algebraic structure. 

\begin{example}
Consider the DHFEs 
\[
(A,B)=\Bigl(\Bigl\{\frac1n\mid n>2\Bigr\},\ \{0.5,0.6\}\Bigr),
\qquad
(C,D)=\bigl((0,0.1],\ \{0.6\}\cup[0.7,0.8]\bigr).
\]
Applying the decision tree of~\cite{JMNS22}, we obtain
\[
A\wedge^0 C=\{0\},\qquad B\vee^0 D=\{0.6\}\cup[0.7,0.8].
\]
Thus,
\[
(A,B)\wedge^*(C,D)=\bigl(\{0\},\,\{0.6\}\cup[0.7,0.8]\bigr).
\]
Similarly,
\[
A\vee^0 C=\Bigl\{\frac1n\mid 2<n<11\Bigr\},\qquad
B\wedge^0 D=\{0.5,0.6\},
\]
and hence
\[
(A,B)\vee^*(C,D)=\Bigl(\Bigl\{\frac1n\mid 2<n<11\Bigr\},\{0.5,0.6\}\Bigr).
\]
Then, as expected, $(A,B)\vee^*(C,D)$ is a DHFE. 
\end{example}

\begin{example}\label{example3}
The following finite example illustrates more clearly the difference between the
classical operations for DHFEs introduced in \cite{DHFS} and the lattice-based
operations proposed in this paper. Let
\[
H_1=(A,B)= (\{0.1,0.2,0.3\},\{0.5,0.6,0.7\}) \quad \text{and} \quad
H_2=(C,D)= (\{0.1,0.3\},\{0.5,0.7\}).
\]
Observe that $A^+ + B^+=1$ and $C^+ + D^+=1$, so both $H_1$ and $H_2$ are
dual hesitant fuzzy elements. Using the lattice operations defined in Theorem~\ref{operationsDHFS}, we obtain
\[
\begin{aligned}
H_1\wedge^* H_2
&= (\{0.1,0.2,0.3\}\wedge^0 \{0.1,0.3\},\;
    \{0.5,0.6,0.7\}\vee^0 \{0.5,0.7\}) \\
&= (\{0.1\},\{0.7\}),
\end{aligned}
\]
and
\[
\begin{aligned}
H_1\vee^* H_2
&= (\{0.1,0.2,0.3\}\vee^0 \{0.1,0.3\},\;
    \{0.5,0.6,0.7\}\wedge^0 \{0.5,0.7\}) \\
&= (\{0.3\},\{0.5\}).
\end{aligned}
\]
In both cases, the resulting elements still satisfy the defining condition on
DHFEs. However, applying the classical operations from \cite{DHFS}, we obtain
\[
\begin{aligned}
H_1\cap_D H_2
&= (A\cap_H C,\; B\cup_H D) \\
&= (\{0.1,0.2,0.3\},\{0.5,0.6,0.7\}) \\
&= H_1,
\end{aligned}
\]
and
\[
\begin{aligned}
H_1\cup_D H_2
&= (A\cup_H C,\; B\cap_H D) \\
&= (\{0.1,0.2,0.3\},\{0.5,0.6,0.7\}) \\
&= H_1.
\end{aligned}
\]
Thus, we have
\[
(H_1\cup_D H_2)\cap_D H_2 = H_1,
\]
which shows that the absorption law does not hold. Consequently, the operations
$\cup_D$ and $\cap_D$ do not define a lattice structure on the class of DHFEs.

This example also highlights a structural limitation of the classical approach:
different elements may share the same minimum and maximum while having very different meaning. As a result, aggregation procedures based on
these operations may lead to nonsense outputs. This behaviour shows the need for operations that are both algebraically consistent and semantically meaningful when aggregating dual hesitant fuzzy
information, such as the lattice-based operations introduced in this paper.
\end{example}

The inclusion of \(\mathrm{D}([0,1])\) into  \(\mathrm{IH}([0,1])\) admits an interval form representation. Since the negation \(N(A)=1-A\) on \(\bigl(P^*([0,1]),\leq^0\bigr)\) is bijective, Theorem~\ref{th:interval} implies that the mapping \(\Psi:\mathrm{IH}([0,1])\to I\bigl(P^*([0,1])\bigr)\) given by \(\Psi(A,B)=[A,1-B]\) is a lattice isomorphism. Consequently, an element \((A,B)\) belongs to \(\mathrm{IH}([0,1])\) if and only if \([A,1-B]\) is a well-defined interval in \(I\bigl(P^*([0,1])\bigr)\), that is, if and only if \(A\leq^0 1-B\). Moreover, the image of \(\mathrm{D}([0,1])\) under \(\Psi\) is  \[\Psi\bigl(D([0,1])\bigr)=\{[A,B]\in I\bigl(P^*([0,1])\bigr) \text{ such that } A^+\leq B^-\}.\]
Indeed, if \((A,C)\in \mathrm{D}([0,1])\), then \(A^+ + C^+ \leq 1\), which is equivalent to \(A^+ \leq 1-C^+ = (1-C)^-\). Since \(\Psi(A,C)=[A,1-C]\), this gives the condition \(A^+ \leq B^-\), where \([A,B]=\Psi(A,C)\). Conversely, if \([A,B]\in I\bigl(P^*([0,1])\bigr)\) satisfies \(A^+\leq B^-\), let us consider \(C=1-B\). Then \(\Psi(A,C)=[A,B]\), and \(A^+\leq B^-=(1-C)^-=1-C^+\) implies \(A^+ + C^+ \leq 1\). Hence \((A,C)\in \mathrm{D}([0,1])\).  Thus,  the following diagram is commutative:
\begin{figure}[ht]
\centering
\begin{tikzcd}[column sep=large, row sep=large]
\mathrm{D}([0,1]) \arrow[r, hook] \arrow[d, "\Psi|_{\mathrm{D}([0,1])}"] &
\mathrm{IH}([0,1]) \arrow[d, "\Psi"] \\
\{[A,B]\in I(P^*([0,1])) \text{ such that } A^+\leq B^-\}
\arrow[r, hook] &
I(P^*([0,1]))
\end{tikzcd}
\end{figure}


\section{Negations on HFSs and extensions to IHFSs and DHFSs}\label{sec:negations}

Negations are fundamental to construct fuzzy connectives, decision making algorithms and inference procedures.  As fuzzy set theory evolved, several types of negations were adapted to new structures and
extensions. Intuitionistic fuzzy negations were introduced
by Atanassov~\cite{atanassov1986intuitionistic,Ata99}.  
Hesitant frameworks also motivated new types of negations. In~\cite{Bedregal-neg}, the
authors proposed typical hesitant fuzzy negations, although, as clarified in
\cite{Li17}, the $\alpha$--normalization procedure used there did not induce a lattice order, and therefore those operators are not proper negations.
Later, several authors refined this notion, either using the partial order
proposed by Garmendia et al.\ in \cite{Garmendia17}, as in \cite{Ye2020}, or adopting the
Xu--Xia order \cite{xuxia11}, as studied in \cite{Santos2014}.  A common topic in all these developments is the need to define negations that respect the underlying order structure. In this section, we present a unified approach to negations across hesitant, intuitionistic hesitant, and dual hesitant fuzzy sets. To this end, we follow the lattice-theoretic framework introduced in the previous section for intuitionistic structures.

\subsection{Negations on the lattice $(P^*([0,1]),\leq^0)$}

For a negation \(n\colon [0,1]\to[0,1]\), we may extend it to hesitant
fuzzy elements by defining $\hat{n}: P^*([0,1]) \to P^*([0,1])$ as
\[
  \hat{n}(A)=\left \{n(a) \text{ such that } a\in A \right \}
\]
for all \(A\in P^*([0,1])\).

\begin{theorem}\label{neg2}
Let $n:[0,1] \to [0,1]$ be a mapping. Then $n$ is a bijective negation if and only if $\hat{n}$ is a bijective negation on $(P^*([0,1]),\leq^0)$. 
In such a case:
\begin{enumerate}[$i)$]
\item $\hat{n}^{-1} = \widehat{n^{-1}}$.
\item $n$ satisfies De Morgan's laws if and only if $\hat{n}$ satisfies De Morgan's laws.
\item $n$ is involutive if and only if $\hat{n}$ is involutive.
\end{enumerate}
\end{theorem}

\begin{proof}
It is straightforward to check that $n$ is a bijective mapping if and only if $\hat{n}$ is a bijective mapping.
Let us assume now that $n$ is a bijective negation. Since \(n(0)=1\) and \(n(1)=0\), we have
\(\hat{n}(\{0\})=\{1\}\) and \(\hat{n}(\{1\})=\{0\}\). It is easy to check that, for every $X,Y \in P^*([0,1])$, $ \hat{n}(X)\smallsetminus \hat{n}(Y) = \hat{n}(X\smallsetminus Y)$ and that,  if $X<Y$, as $\hat{n}$ is bijective, then $\hat{n}(X)>\hat{n}(Y)$. 
Now, if $A\leq^0 B$, then $A< B\smallsetminus A$ and $A\smallsetminus B<B$. Therefore $\hat{n}(A)>\hat{n}(B\smallsetminus A)$ and $\hat{n}(A\smallsetminus B) > \hat{n}(B)$.  Since $\hat{n}(B)\smallsetminus \hat{n}(A)= \hat{n}(B\smallsetminus A)$ and 
$\hat{n}(A)\smallsetminus \hat{n}(B)= \hat{n}(A\smallsetminus B)$, we  obtain that $\hat{n}(A)>\hat{n}(B)\smallsetminus \hat{n}(A)$ and $\hat{n}(A)\smallsetminus \hat{n}(B) > \hat{n}(B)$. Consequently, $\hat{n}(B) \leq^0 \hat{n}(A)$.

Conversely, $\hat{n}(\{0\})=\{n(0)\} = \{1\}$ and $\hat{n}(\{1\})=\{n(1)\} = \{0\}$, so $n(0)=1$ and $n(1)=0$. Now, if $a\leq b$, $\{a\}\leq^0 \{b\}$. Then $\hat{n}(\{b\})\leq^0 \hat{n}(\{a\})$, and $\{n(b)\}\leq^0 \{n(a)\}$, so $n(b)\leq n(a)$.

$i)$ is straightforward, since $\widehat{fg}=\hat{f}\hat{g}$ for any mappings $f$ and $g$.

$ii)$ is a consequence of $i)$ and Proposition \ref{neg-ret}. The statement about De Morgan's laws follows from Proposition \ref{neg-ret} and from the fact that $\hat{n}^{-1}=\widehat{n^{-1}}$.

$iii)$ also follows from $i)$.
\end{proof}

\begin{example}
From the standard negation \(n_S(x)=1-x\), we may consider
\[
  \hat{n}_S(A)=\{1-a\mid a\in A\}=1-A.
\]
This is clearly an involutive \(\le^0\)-negation on \(P^*([0,1])\). On the other hand, we may consider $n(x) = 1-x^2$ for any $x\in [0,1]$. It is extended to the negation $$\hat{n}(A) = 1- A^2= \{1- a^2 \text{ such that } a\in A\},$$ for any $A\in P^*([0,1])$. Hence, by Theorem \ref{neg2}, the negation $\hat{n}$ is bijective and verifies De Morgan's laws. Nevertheless, it is not involutive.
\end{example}

\begin{example} Not all negations on $P^*([0,1])$ come from a negation on $[0,1]$ in this way. Consider the operator \(N(A)=\{1-A^-\}\) for any $A\in P^*([0,1])$. Note that $A\leq^0 B$ implies $A^-\leq B^-$, and then $1-B^- \leq 1-A^-$. Thus $N(B)=\{1-B^-\}\leq^0 \{1-A^-\}=N(A)$. Additionally, $N(\{0\})=\{1\}$ and $N(\{1\})=\{0\}$, so $N$ is a negation with respect to the symmetric order.

Suppose now that $N=\hat{n}$ for some negation $n:[0,1]\to [0,1]$. Hence, $ \{1\}= N(\{0,1\})= \{n(0),n(1)\}$, so $n(1)=1$, a contradiction. 
\end{example}

\begin{theorem}\label{TNeg}
Let \(N\colon P^*([0,1])\to P^*([0,1])\) be a bijective \(\le^0\)-negation satisfying De Morgan's laws.  
The following statements are equivalent:
\begin{enumerate}
\item[$(i)$] \(N=\hat{n}\) for some negation $n:[0,1]\to [0,1]$.
\item[$(ii)$] \(N^{-1}=\hat{m}\) for some negation $m:[0,1]\to [0,1]$.
\item[$(iii)$] Whenever \(A\subseteq B\), one has \(N(A)\subseteq N(B)\) and $N^{-1}(A)\subseteq N^{-1}(B)$.
\item[$(iv)$]  \(A\subseteq B\) if and only if \(N(A)\subseteq N(B)\).
\end{enumerate}
\end{theorem}

\begin{proof} $i)$ $\Leftrightarrow$ $ii)$ follows from Theorem \ref{neg2} and Proposition \ref{neg-ret}, 
whilst $iii)$ $\Leftrightarrow$ $iv)$ is trivial.
 From this, the implication \((i)\Rightarrow(iii)\) is also clear.  
For the converse, we first show that \(N\) maps singletons to singletons.
Let \(y\in N(\{x\})\). Then \(\{y\}\subseteq N(\{x\})\), and by~($iii$), 
\[
   N^{-1}(\{y\})\subseteq N^{-1}(N(\{x\}))=\{x\},
\]
so \(N^{-1}(\{y\})=\{x\}\).  
If \(z\in N(\{x\})\) with \(y\ne z\), then both
\(N^{-1}(\{y\})=\{x\}\) and \(N^{-1}(\{z\})=\{x\}\), contradicting injectivity of \(N^{-1}\). Thus \(N(\{x\})\) is a singleton. Similarly, one may prove that $N^{-1}$ maps singletons to singletons.

Define the map \(n\colon[0,1]\to[0,1]\) given by \(n(x)\) to be the unique element such that \(N(\{x\})=\{n(x)\}\), and, \(m\colon[0,1]\to[0,1]\) given by \(m(x)\) to be the unique element such that \(N^{-1}(\{x\})=\{m(x)\}\). Note that $n$ are $m$ are inverses to each other. Indeed, let $x\in [0,1]$, hence, by definition, $\{nm(x)\}=N(\{m(x)\})=NN^{-1}(\{x\})=\{x\}$, so that $nm(x)=x$. Similarly, $mn(x)=x$ for any $x\in [0,1]$. Hence, $n$ and $m$ are bijective and $n^{-1}=m$.

Finally, let us prove that, for any $A\in P([0,1])^*$, $N(A)=\{n(a) \text{ such  that } a\in A\}$. Given $x\in N(A)$, $\{x\}\subseteq N(A)$. Then, by $(iii)$, $N^{-1}(\{x\})\subseteq N^{-1}N(A)=A$.
Now, $N^{-1}(\{x\})=\{n^{-1}(x)\}$, so $n^{-1}(x)\in A$ and then $x=nn^{-1}(x)\in \{n(a) \text{ such that } a\in A\}=n(A)$. Conversely, let $a\in A$, then $\{a\}\subseteq A$, and, by $(iii)$, $\{n(a)\}=N(\{a\})\subseteq N(A)$. Thus $n(a)\in N(A)$.

\end{proof}

\subsection{Negations on $L$-intuitionistic fuzzy elements}

Let \(L\) be a lattice and let \(N\colon L\to L\) be a bijective negation verifying De Morgan's laws. We may consider again the lattice \[L^\#_N=\{(a,b)\in L\times L \mid a\le_L N(b)\},\]
equipped with the order \(\le_\#\).   Observe that, whenever $N$ is involutive, this implies that $a\leq_L N(b)$ if and only if $b\leq_L N(a)$, that is $(a,b)\in L_N^\#$ if and only if $(b,a)\in L_N^\#$. Then there is a natural negation on $L_N^\#$ that maps a pair $(a,b)$ onto $(b,a)$.

Let \(N_0,N_1\colon L\to L\) be negations satisfying $N_0\leq N_1$, that is,
\(N_0(a)\le N_1(a)\) for every \(a\in L\).
We consider the mapping
\begin{equation}\label{delta}
   \mathcal{M}\colon L^\#_N\longrightarrow L^\#_N,
\end{equation}
defined as  \( \mathcal{M}(a,b)=\bigl(N_0(N(b)),\, N^{-1}(N_1(a))\bigr)
\)
for any pair $(a,b)\in L_N^\#$. Since $N$ is bijective and verifies De Morgan's laws, $\mathcal{M}$ can be written as the composition of the mappings
\begin{equation}\label{comm_square}\begin{tikzcd}[row sep=4em, column sep=5.5em]
(L_N^\#,\leq_\#) 
    \arrow[r, "\Psi"] 
    \arrow[d, "\mathcal{M}"', dashed] 
  & (I(L),\le_{I}) 
        \arrow[d, "N_I"] \\
(L_N^\#,\leq_\#) 
  & (I(L),\le_{I})   \arrow[l, "\Psi^{-1}"'] 
\end{tikzcd}\end{equation}
where $\Psi$ is the lattice isomorphism considered in Section \ref{sec31} and given by $\Psi(a,b)=[a,N(b)]$ for any $(a,b)\in L_N^\#$, and $N_I$ is the mapping on the lattice of intervals given by $N_I([x,y])=[N_0(y),N_1(x)]$ for any interval $[x,y]$ in $L$.
\begin{theorem}\label{neg1}
Under the above conditions, \(\mathcal{M}\) is an \(\le_\#\)-negation on \(L^\#_N\).  
Moreover, \(\mathcal{M}\) is bijective (respectively, verifies De Morgan's laws) if and only if \(N_0\) and $N_1$ are bijective (respectively, verify De Morgan's laws).  \(\mathcal{M}\) is involutive if and only if $N_0$ is involutive and \(N_0=N_1\).
\end{theorem}
\begin{proof}
The result follows from the above comments and \cite[Lemma 21 and Corollary 23]{LMNS2021}. Indeed, $I(L)$ may be identified with the set of order-preserving mappings $\mathrm{Hom}(\mathbf{2},L)$ from the two-elements Boolean algebra $\mathbf{2}$ onto the lattice $L$. Consider the family 
$\{N_0,N_1\}$ 
and the decreasing map $\sigma:\mathbf{2} \to \mathbf{2}$ defined as $\sigma(0)=1$ and $\sigma(1)=0$. By \cite[Lemma 21]{LMNS2021}, the mapping $N^\sigma:\mathrm{Hom}(\mathbf{2},L) \to \mathrm{Hom}(\mathbf{2},L)$, given by $N^\sigma(f)(x)=N_x(f(\sigma(x)))$ for any $f\in \mathrm{Hom}(\mathbf{2},L)$ and $x=0,1$, is a negation. It is straightforward to check that, in this setting,  $N^\sigma=N_I$. Since $\Psi$ is a lattice isomorphism, this yields that $\mathcal{M}$ is also a negation. 

Now, since the commutative square in (\ref{comm_square}) holds and $\Psi$ is a lattice isomorphism, $\mathcal{M}$ is bijective if and only if $N_I$ is bijective, if and only if $N_0$ and $N_1$ are bijective. Actually, $\mathcal{M}$ verifies De Morgan's laws (it is a lattice anti-homomorphism), if and only if $N_I$ verifies De Morgan's laws, if and only if $N_0$ and $N_1$ verify De Morgan's laws. Analogously, $\mathcal{M}$ is involutive if and only if $N_I$ is involutive. By \cite[Corollary 23]{LMNS2021}, this is equivalent to $N_0=N_1$ is involutive. 
\end{proof}

\begin{remark}
Following \cite[Lemma 25]{LMNS2021}, and a similar analysis as the one developed above, there exist two additional ways to design negations on $L^\#_N$ from negations on $L$. Namely, given negations $N_0, N_1: L\to L$ with $N_0\leq N_1$, we may define $\mathcal{M}: L_N^\# \to L_N^\#$ as:
\begin{itemize}
\item $\mathcal{M}(a,b)=(N_0(a),N^{-1}N_1(a))$, or
\item $\mathcal{M}(a,b)=(N_0N(b),N^{-1}N_1N(b))$,
\end{itemize}
for any $(a,b)\in L_N^\#$. However, these negations are not involutive nor bijective regardless of whether $N_0$ and $N_1$ are so.
\end{remark}

It is possible to proceed on the opposite way. Given a negation $M:L_N^\# \to L_N^\#$ we may associate to it two mappings:
\begin{itemize}
\item $M_0=\pi_1 M \psi: L \to L$, and 
\item $M_1=N\pi_2 M \psi: L \to L$, 
\end{itemize}
where $\pi_1,\pi_2:L\times L \to L$ are the projections to the first and second components, respectively, and $\psi(a)=(a,N^{-1}(a))$ for any $a\in L$.

\begin{lemma}
The mappings $M_0$ and $M_1$ are negations on $L$ such that $M_0\leq M_1$.
\end{lemma}
\begin{proof}
Firstly, $M_0(0)=\pi_1 M \psi(0)=\pi_1M(0,1)=\pi_1(1,0)=1$ and $M_0(1)=\pi_1 M \psi(1)=\pi_1M(1,0)=\pi_1(0,1)=0$. Now, let $a,b\in L$ with $a\leq_L b$. Hence, by Proposition \ref{prop:emb}, $(a,N^{-1}(a))\leq_\# (b,N^{-1}(b))$, and, since $M$ is a negation on $L_N^\#$, $M(b,N^{-1}(b))\leq_\# M(a,N^{-1}(a))$. In particular,
$$M_0(b) = \pi_1M(b,N^{-1}(b)) \leq_L \pi_1M(a,N^{-1}(a)) = M_0(a).$$
Almost verbatim, it may be proved that $M_1$ is a negation on $L$. Finally, for any $a\in L$, $\psi(a)=(a,N^{-1}(a))\in L_N^\#$, and then $M\psi(a)\in L_N^\#$. In particular, by definition,
$$M_0(a) =\pi_1M\psi(a) \leq_L  N\pi_2M\psi(a) =M_1(a).$$
\end{proof}
We have then two mappings $\Gamma$ and $\Delta$, between the class of all negations on $L_N^\#$, $\mathcal{N}eg(L_N^\#)$, and the class $I(\mathcal{N}eg(L))$ formed by all pairs $(N_0,N_1)$ of negations on $L$ with $N_0\leq N_1$,
$$\begin{tikzpicture}[>=Stealth, node distance=4cm, thick]
    \node (A) {$\mathcal{N}eg(L_N^\#)$};
    \node (B) [right of=A] {$I(\mathcal{N}eg(L)),$};

    \draw[->, transform canvas={yshift =1mm}] (A) -- (B) node[midway, above] {$\Gamma$};

    \draw[->,  transform canvas={yshift =-1mm}] (B) -- (A) node[midway, below] {$\Delta$};
\end{tikzpicture}
$$
where $\Gamma(M)=(M_0,M_1)$ for any $M\in \mathcal{N}eg(L_N^\#)$, and, for any $(N_0,N_1)\in I(\mathcal{N}eg(L))$, $\Delta(N_0,N_1)=\mathcal{M}$ is as defined in (\ref{delta}).

\begin{proposition}
The composition $\Gamma \Delta$ is the identity on $I(\mathcal{N}eg(L))$, that is to say, $\Delta$ defines an embedding from $I(\mathcal{N}eg(L))$ into $\mathcal{N}eg(L_N^\#)$.
\end{proposition}
\begin{proof}
Let $(N_0,N_1)\in I(\mathcal{N}eg(L))$, and $(T_0,T_1)=\Gamma \Delta(N_0,N_1)$. Denote $\mathcal{M}=\Delta(N_0,N_1)$. Now, for any $a\in L$,
$$\begin{array}{rl} T_0(a) & = \pi_1\mathcal{M}\,\psi(a)\\
& = \pi_1\mathcal{M}(a,N^{-1}(a)) \\
& = \pi_1 (N_0NN^{-1}(a),N^{-1}N_1(a))\\
& = N_0NN^{-1}(a) \\
&  = N_0(a), \end{array}$$
and
$$\begin{array}{rl} T_1(a) & = N\pi_2\mathcal{M}\,\psi(a)\\
& = N\pi_2\mathcal{M}(a,N^{-1}(a)) \\
& =N \pi_2 (N_0NN^{-1}(a),N^{-1}N_1(a))\\
& = NN^{-1}N_1(a) \\
&  = N_1(a). \end{array}$$
\end{proof}

\begin{definition} Let $L$ be a lattice and $N:L\to L$ be a bijective negation verifying De Morgan's laws. A negation $\mathcal{M}$ on $L^\#_N$ is said to be \emph{representable} if it belongs to the image of $\Delta$, or, equivalently, there exists $N_0$ and $N_1$ negations on $L$ with $N_0\leq N_1$ such that  \( \mathcal{M}(a,b)=\bigl(N_0(N(b)),\, N^{-1}(N_1(a))\bigr)
\)
for any pair $(a,b)\in L_N^\#$. In \cite{LMNS2021}, if $L=[0,1]$, these negations are called $\sigma$-representable for $\sigma: \textbf{2} \to \textbf{2}$ the mapping $\sigma(0)=1$ and $\sigma(1)=0$.

\end{definition}
\begin{proposition}
Let $L$ be a lattice and $N:L\to L$ be a bijective negation verifying De Morgan's laws. Let $\mathcal{M}$ be a negation on $L^\#_N$. The following assertions are equivalent:
\begin{enumerate}[$i)$]
\item $\mathcal{M}$ is representable.
\item $\pi_1(\mathcal{M}(a,b))=\pi_1(\mathcal{M}(0,b)) = \pi_1(\mathcal{M}(N(b),b))$ and $\pi_2(\mathcal{M}(a,b)) =\pi_2(\mathcal{M}(a,0))= \pi_2(\mathcal{M}(a,N^{-1}(a))$ for any $a,b\in L$. That is to say, the first projection of $\mathcal{M}(a,b)$ only depends on $b$, and the second projection of $\mathcal{M}(a,b)$ only depends on $a$.
\end{enumerate}
\end{proposition}
\begin{proof}
$M$ is representable if and only if $M$ belongs to the image of $\Delta$ if and only if $\Delta \Gamma(M)=M$. Let us suppose that $\Gamma(M)=(M_0,M_1)$. Hence, $M$ is representable if and only if $\Delta\Gamma(M)=\Delta(M_0,M_1)=(M_0N\times N^{-1}M_1)\tau = M$, where $\tau$ is the standard swap operator $\tau(a,b)=(b,a)$. This is equivalent to $M(a,b)=(M_0N(b), N^{-1}M_1(a))$ for all $a,b\in L$, or equivalently
$\pi_1M(a,b)=M_0N(b)=\pi_1M\psi N(b)=\pi_1M(N(b),b)$ and $\pi_2M(a,b)=N^{-1}M_1(a)=N^{-1}N\pi_2 M\psi (a)=\pi_2M(a,N^{-1}(a))$ for all $a,b\in L$.
\end{proof}

\begin{example}
Not every negation on $L^\#_N$ is representable. Let $L = [0,1]$ with the standard negation $N(x) = 1 - x$. Define the injective mapping 
$M : L^\#_N \to L^\#_N$ by
\[
M(a,b) = \bigl(b(1-a),\, a\bigr),
\]
for any $(a,b)\in L_N^\#$. 
Observe that $M(a,b) \in L^\#_N$ whenever $(a,b) \in L^\#_N$, i.e., $a + b \leq 1$. Indeed,
\[
b(1-a) + a = a + b - ab \leq a + b \leq 1.
\]
Also, it is easy to check that $M(0,1)=(1,0)$ and $M(1,0)=(0,1)$.
On the other hand, $M$ is antitone with respect to the order $\leq_\#$. If $(a,b) \leq_\# (c,d)$, then $a \leq c$ and $b \geq d$. It follows
\begin{itemize}
\item  $(1-c)\leq (1-a)$, so $d(1-c)\leq b(1-a)$, and,
\item $a\leq c$.
\end{itemize}
Thus $M(c,d)\leq_\#M(a,b)$.

Finally, $M$ is not representable in the form induced by negations $N_0, N_1$ on $[0,1]$, since first component depends simultaneously on $a$ and $b$. Hence, $\pi_1(M(a,b))=b(1-a)$, so $\pi_1(M(0,b))=b\not = 0.5 \cdot b=\pi_1(M(0.5,b))$. Thus $M$ provides a non-representable negation.
\end{example}

\subsection{Negations on intuitionistic hesitant fuzzy sets}

The previous results allow us to transfer negations defined on the
 lattice of HFEs, under the symmetric order, to the intuitionistic
hesitant framework and, by restriction, to DHFSs. Combining Theorems~\ref{neg1} and~\ref{neg2}, we may now derive negations on the lattice
\[
  \mathrm{IH}([0,1])=\{(A,B)\in P^*([0,1])\times P^*([0,1])\mid A\le^0 1-B\}.
\]

\begin{theorem}\label{neg3}
Let \(n\) be  a bijective negation on \([0,1]\).
Then
\[
  \mathcal{M}(A,B)
    =\bigl(\hat{n}(1-B),\, 1-\hat{n}(A)\bigr),
\]
for any $(A,B)\in \mathrm{IH}([0,1])$, defines a negation on \(\mathrm{IH}([0,1])\).  
Moreover, \(\mathcal{M}\) is involutive if and only if \(n\) is involutive.
\end{theorem}
\begin{proof}
By Theorem~\ref{neg2}, the pointwise extension $\hat n$ is a bijective negation on $(P^*([0,1]),\leq^0)$. Apply Theorem~\ref{neg1} to the lattice $(P^*([0,1]),\leq^0)$ endowed with the involutive negation \(N(A)=1-A\), and negations $N_0=N_1=\hat n$.
\end{proof}

\begin{corollary}
Under the same hypotheses as Theorem~\ref{neg3}, the map $\mathcal{M}(A,B)=\bigl(\hat{n}(1-B),\,1-\hat{n}(A)\bigr)$
for any $(A,B)\in \mathrm{D}([0,1])$, is a negation on \(\mathrm{D}([0,1])\).  
It is involutive precisely when \(n\) is involutive.
\end{corollary}
\begin{proof}
By Theorem \ref{neg3}, it is enough to prove that $\mathcal{M}$ is well-defined. Let then \((A,B)\in \mathrm{D}([0,1])\), so \(A^++B^+\le1\).
For any \(a\in A\) and \(b\in B\), we have \(a\le 1-b\).
Since \(n\) is decreasing,
\[
   n(1-b)\le n(a),
\]
and therefore
\[
   n(1-b)+ \bigl(1-n(a)\bigr) \le1.
\]
Taking suprema over \(A\) and \(B\) yields
\[
  \bigl\{n(1-b)\mid b\in B\bigr\}^+
  +
  \bigl\{1-n(a)\mid a\in A\bigr\}^+
  \le 1,
\]
which proves \(\mathcal{M}(A,B)\in \mathrm{D}([0,1])\).
\end{proof}

\begin{example}
For the standard fuzzy negation \(n_S(x)=1-x\) for any \(x\in [0,1]\),
\[
   \mathcal{M}(A,B)
     =\bigl(\hat{n}_S(1-B),\, 1-\hat{n}_S(A)\bigr)
     =(B,A),
\]
which is the natural dual swapping operator. This is valid for IHFEs as well as for DHFEs.
\end{example}

\begin{example}
Consider the map $M:\mathrm{IH}([0,1])\to \mathrm{IH}([0,1])$ given by $$M(A,B)=(1-A,A)$$ for any $(A,B)\in \mathrm{IH}([0,1])$. If $(A,B)\in \mathrm{IH}([0,1])$, then $(1-A,A)\in \mathrm{IH}([0,1])$, since $1-A\leq^0 1-A$, so $M$ is well-defined. Moreover, $M(\{0\},\{1\})=(\{1\},\{0\})$ and $M(\{1\},\{0\})=(\{0\},\{1\})$. Now, if $(A,B)\leq^*(C,D)$, then $A\leq^0 C$ and $D\leq^0 B$. Then $1-C\leq^0 1-A$, and therefore
\[
M(C,D)=(1-C,C)\leq^*(1-A,A)=M(A,B).
\]
Hence $M$ is a negation on $\mathrm{IH}([0,1])$. Note that it is not representable, since
$\pi_1(M(A,B))=1-A$
depends on $A$.

However, it is not a negation on $D([0,1])$ because the map is not well-defined. Indeed, consider $A=\{0.1,0.9\}$ and $B=\{0.5\}$, so $(A,B)\in \mathrm{D}([0,1])$. Hence $M(A,B)=(\{0.1,0.9\},\{0.1,0.9\})$. But  $(\{0.1,0.9\},\{0.1,0.9\})\notin \mathrm{D}([0,1])$. 
\end{example}

\begin{remark}
When the hesitant components reduce to singletons, the structure
$IH([0,1])$ collapses to the classical lattice of intuitionistic fuzzy
elements. In this case, the negations described in Theorem~\ref{neg3} reduce to
the usual intuitionistic fuzzy negations studied by Atanassov and
subsequent authors.
Therefore, the present construction can be seen as an extension
of classical intuitionistic negations to the hesitant and dual hesitant
framework.
\end{remark}

\section{Conclusions and future work}\label{sec:conclusion}

In this paper we have studied the algebraic structure of dual hesitant fuzzy sets from a lattice-theoretic point of view. Since the classical operations on DHFSs do not generate a lattice, we have proposed an alternative approach based on the construction of intuitionistic fuzzy structures over bounded lattices. The results suggest that working in a larger space and then restricting back to the original model provides a natural way to obtain well-defined operations and functions on dual hesitant fuzzy sets, without modifying their defining constraints. 

The approach is based on a series of embeddings, understood as inclusions that are compatible with the corresponding lattice operations. These embeddings between fuzzy, hesitant, intuitionistic and dual hesitant models show that these classes are closely related and can be considered within a common setting. From this point of view, the different ways of representing uncertainty provided by them correspond to different descriptions of the same underlying information. In practice, this allows different types of uncertainty to be handled simultaneously within a single framework.

 A central role in this methodology is played by the lattice $L_N^\#$, which provides the algebraic setting where the previous embeddings can be consistently defined. Its relation with the lattice of intervals of $L$ shows that the framework is connected with standard ordered structures. Intuitionistic hesitant fuzzy sets can thus be seen as an intermediate structure between interval-valued and hesitant information.

 The results also suggests that the same approach may be used to define other operations, such as implications, aggregation operators or score functions, by working in the extended lattice setting and then restricting them to dual hesitant fuzzy sets. It would also be of interest to explore possible applications in problems where different types of uncertainty need to be combined.

\end{document}